\documentclass[journal]{IEEEtran}
\usepackage{amsmath,amsfonts}
\usepackage{algorithmic}
\usepackage{algorithm}
\usepackage{array}
\usepackage[caption=false,font=normalsize,labelfont=sf,textfont=sf]{subfig}
\usepackage{textcomp}
\usepackage{stfloats}
\usepackage{url}
\usepackage{verbatim}
\usepackage{graphicx}
\usepackage{cite}
\def\BibTeX{{\rm B\kern-.05em{\sc i\kern-.025em b}\kern-.08em
		T\kern-.1667em\lower.7ex\hbox{E}\kern-.125emX}}
\usepackage[colorlinks=true, citecolor=blue, linkcolor=blue, urlcolor=blue]{hyperref}
\usepackage{graphicx}

\usepackage{booktabs}
\usepackage{array}
\usepackage{multirow}        % 支持跨行合并单元格
\usepackage[table]{xcolor}   % 支持表格背景颜色
\usepackage{makecell}
\usepackage{amsmath}
\usepackage{subfig}
\begin{document}

\title{FAQC-DETR: Foreground Prior-Guided Asymmetric Query Competition for Maritime Small Object Detection}

\author{Chenfei Hou,~\IEEEmembership{Student Member, IEEE, } Hui Xu, Henglai Wei,~\IEEEmembership{Member, IEEE,} Hui Zhang,~\IEEEmembership{Fellow, IEEE,} Tianshi Xu
        % <-this % stops a space
\thanks{This work was supported by the 2026 Pioneer Project of Jiangxi Province under Contract No.~20262ABE010007. \textit{(Corresponding author: Hui Zhang.)}}%
\thanks{Chenfei Hou, Henglai Wei, and Hui Zhang are with the School of Transportation Science and Engineering, Beihang University, Beijing 100191, China (e-mail: chenfeihou@buaa.edu.cn; henglaiwei@buaa.edu.cn; huizhang285@buaa.edu.cn).}%
\thanks{Hui Xu is with the Hangzhou International Innovation Institute of Beihang University, Hangzhou 311100, China (e-mail: huixu@buaa.edu.cn).}}

\markboth{Journal of \LaTeX\ Class Files,~Vol.~14, No.~8, August~2026}%
{Shell \MakeLowercase{\textit{et al.}}: A Sample Article Using IEEEtran.cls for IEEE Journals}


\maketitle

\begin{abstract}
In maritime search and rescue, background pruning reduces computation but risks missing small objects. Spatial weighting mitigates this risk by focusing on potential objects while retaining image-wide information. However, stronger visual responses to background clutter can still cause missed detections. In this paper, we propose Foreground Prior-Guided Asymmetric Query Competition (FAQC-DETR), a detection transformer that employs a soft foreground prior to help objects with weak visual responses compete for limited query slots while retaining all image regions. Specifically, we first construct this prior through ambiguity-weighted matching of local embeddings against background prototypes. Because the prior may favor clutter or miss objects resembling the surrounding water, we further propose an asymmetric query competition mechanism. Candidate positions whose prior exceeds the mean receive a bounded gain that decreases as visual confidence rises, whereas all others retain their original scores. Finally, we propose lightweight multi-scale fusion to form the decoder’s complete feature memory more efficiently. Experiments on the SeaDronesSee and TinyWOD datasets show that FAQC-DETR outperforms state-of-the-art methods on key detection metrics while requiring lower computational cost. Moreover, we deploy and test FAQC-DETR in field trials, confirming effective real-time detection amid strong background clutter. Our open-source code is available at \url{https://github.com/crossdomainrobot/FAQC-DETR}.
\end{abstract}

\begin{IEEEkeywords}
 Maritime search and rescue, detection transformer, foreground prior modeling, query selection, small-object detection.
\end{IEEEkeywords}

\section{Introduction}
\IEEEPARstart{A}{s} the blue economy has expanded, more people have taken part in maritime activities. Adverse sea conditions and inadequate safety awareness can increase accident risk \cite{Wang2021MarineAccidentSeverity}. According to annual Cospas--Sarsat reports, maritime search and rescue (SAR) incidents have remained frequent and shown an overall upward trend in recent years \cite{COSPAS_SARSAT_SAR_Statistics}. Maritime SAR operations increasingly rely on long-endurance flying platforms \cite{Hou2026CrossDomainRobotics,Zhang2025ZincAdditive} that integrate perception, planning, and control \cite{Zhang2026FIRReplay}. To plan a rescue maneuver, a platform must first locate the person in distress, who may occupy only a small fraction of an aerial image. The difficulty of this task has prompted extensive research on maritime small-object detection (MSOD) \cite{Serra2020SearchRescue,Zhang2023LargeScaleSmallObjectDetection}.

Drawing on the taxonomy in \cite{Zhang2023LargeScaleSmallObjectDetection}, we group MSOD methods into five families, four of which distinguish small objects from complex sea backgrounds. Sample-oriented methods rebalance the distribution of training samples \cite{MartinezEsteso2025Synthetic}. By contrast, scale-aware methods adapt feature representations to object size \cite{Xu2024YoloOW,Li2023LSKNet}. Attention-based methods emphasize informative features \cite{TMECHEagleEye2025,NatCommun2024MethaneViT}; context-modeling methods instead exploit cues from the surrounding scene \cite{Wu2023UIUNet}. The fifth family, focus-and-detect (FAD) methods \cite{Liu2025ESOD,Wang2026ZoomDet}, first use coarse localization or foreground priors to restrict the search space to candidate regions and then perform fine-grained detection only there, avoiding redundant computation over large background regions. Overall, these methods balance detection accuracy and computational efficiency \cite{Zhang2026GlanceFocusGaze}.

In most MSOD datasets, small objects are sparsely distributed across airborne maritime SAR images. In SeaDronesSee Object Detection v2 (ODv2)~\cite{Varga2022SeaDronesSee}, for example, the median number of annotated objects per image is six, and individual bounding boxes cover, on average, only 0.13\% of the image area~\cite{Chen2026MRUYOLO,Xu2026TinyWOD}. The water surface typically occupies most of the image and exhibits relatively homogeneous texture~\cite{Hong2026HashEye}. These characteristics favor FAD methods, as background homogeneity facilitates the localization of potential object regions, while object sparsity allows the search space to be reduced without excluding most objects. For instance, Koyun et al. use Gaussian mixture models to generate training annotations for object cluster localization~\cite{Koyun2022FocusAndDetect}. Chen et al. develop a regression model that ranks regions by the expected improvement in detection accuracy from re-examination~\cite{Chen2026MRUYOLO}, while Hong et al. use locality-sensitive hashing to discard background patches and reassemble the remaining patches for detection~\cite{Hong2026HashEye}. On SeaDronesSee~\cite{Varga2022SeaDronesSee}, Chen et al. report that selectively re-examining regions after full-image detection achieves higher accuracy and requires fewer passes than exhaustive slicing~\cite{Chen2026MRUYOLO}. However, a second pass can recover a missed object only if its location falls within a selected region, whereas discarding patches before detection can exclude objects altogether. Indeed, Hong et al. find that more aggressive background pruning increases the proportion of objects lost in SeaDronesSee~\cite{Varga2022SeaDronesSee} video sequences~\cite{Hong2026HashEye}. Spatial weighting offers an alternative that mitigates this risk by emphasizing potential object regions while retaining image-wide information. Liu et al. incorporate coordinate attention into multi-scale feature fusion~\cite{Liu2025MFEFYOLO}, while Li et al. use object heatmaps derived from deep features to reweight shallow features while preserving the original features in a parallel branch~\cite{Li2026SAQYOLO}. Both methods suppress background responses and enhance object features without discarding entire regions. Preserving an object's features, however, does not guarantee that its location will be selected for query initialization. In detection transformers that initialize queries from encoder features, numerous candidate positions compete for a limited number of query slots. At sea, background clutter can elicit stronger visual responses than genuine objects~\cite{Hong2026HashEye,Li2026SAQYOLO}. Ranking candidate positions solely by visual response can therefore favor clutter over objects with weak responses~\cite{Zhao2024RTDETR,Chen2026TQDETR}. TQ-DETR~\cite{Chen2026TQDETR} addresses this issue by dividing query slots between semantic and prior-guided candidates. Can we exploit the relative homogeneity of the water surface to guide query selection, compensating for weak object responses while preserving the ability to detect objects missed by the foreground prior?

To this end, this paper proposes FAQC-DETR, a model for MSOD. We formulate spatial focusing as competition among candidate positions across the image for a fixed number of query slots. We weight each candidate position's distance to its nearest background prototype by match ambiguity, estimated from the relative gap between the two smallest distances. Recalibrating these scores for each image produces a soft foreground prior. The prior influences only the selection of initial queries, leaving the complete multi-scale feature memory available to the decoder. Objects resembling the water may receive low prior scores, whereas sea foam and specular reflections may receive high scores. We therefore propose an asymmetric query competition mechanism that uses visual confidence to regulate the influence of the prior. When the local prior exceeds its image-wide mean, we add to the content score a bounded gain that grows with the excess above the mean and decreases as visual confidence rises. This gain helps weak objects cross the selection boundary, whereas objects missed by the prior remain eligible on visual evidence. To reduce full-image fusion cost, we aggregate fine-scale features before channel projection and remove redundant concatenation of coarse-scale features. We evaluate FAQC-DETR on SeaDronesSee \cite{Varga2022SeaDronesSee} and TinyWOD \cite{Xu2026TinyWOD}, using the complex backgrounds in TinyWOD \cite{Xu2026TinyWOD} to test whether it remains effective when the water surface is less homogeneous. We also deploy FAQC-DETR on an NVIDIA Jetson AGX Orin and evaluate its performance under field conditions. Our main contributions are summarized as follows.

\begin{enumerate}
	
	\item A soft foreground prior is constructed through ambiguity-weighted background prototype matching and per-image recalibration, providing complementary localization cues for weakly responding objects.
	
	\item To account for prior errors, an asymmetric query competition mechanism compensates for weak responses through bounded, confidence-dependent gains without excluding tokens missed by the prior.
	
	\item With the complete feature memory retained for decoding, fine-scale features are aggregated before channel projection and redundant coarse-scale concatenation is removed to reduce multi-scale fusion cost.
	
	\item Beyond dataset-based experiments, we conduct deployment tests and field trials, release FAQC-DETR as open-source code, and archive the associated resources \cite{crossdomainrobot2026fpsdetr} on Zenodo for long-term preservation.
	
\end{enumerate}

Section~\ref{method} describes the design of FAQC-DETR, Section~\ref{experiment} details the experimental setup, results, analysis, and visualizations, and Section~\ref{conclusion} concludes the paper.

\section{Proposed Method}\label{method}
\subsection{Overview of FAQC-DETR}

\begin{figure*}[ht]
	\centering
	\includegraphics[width=.95\linewidth]{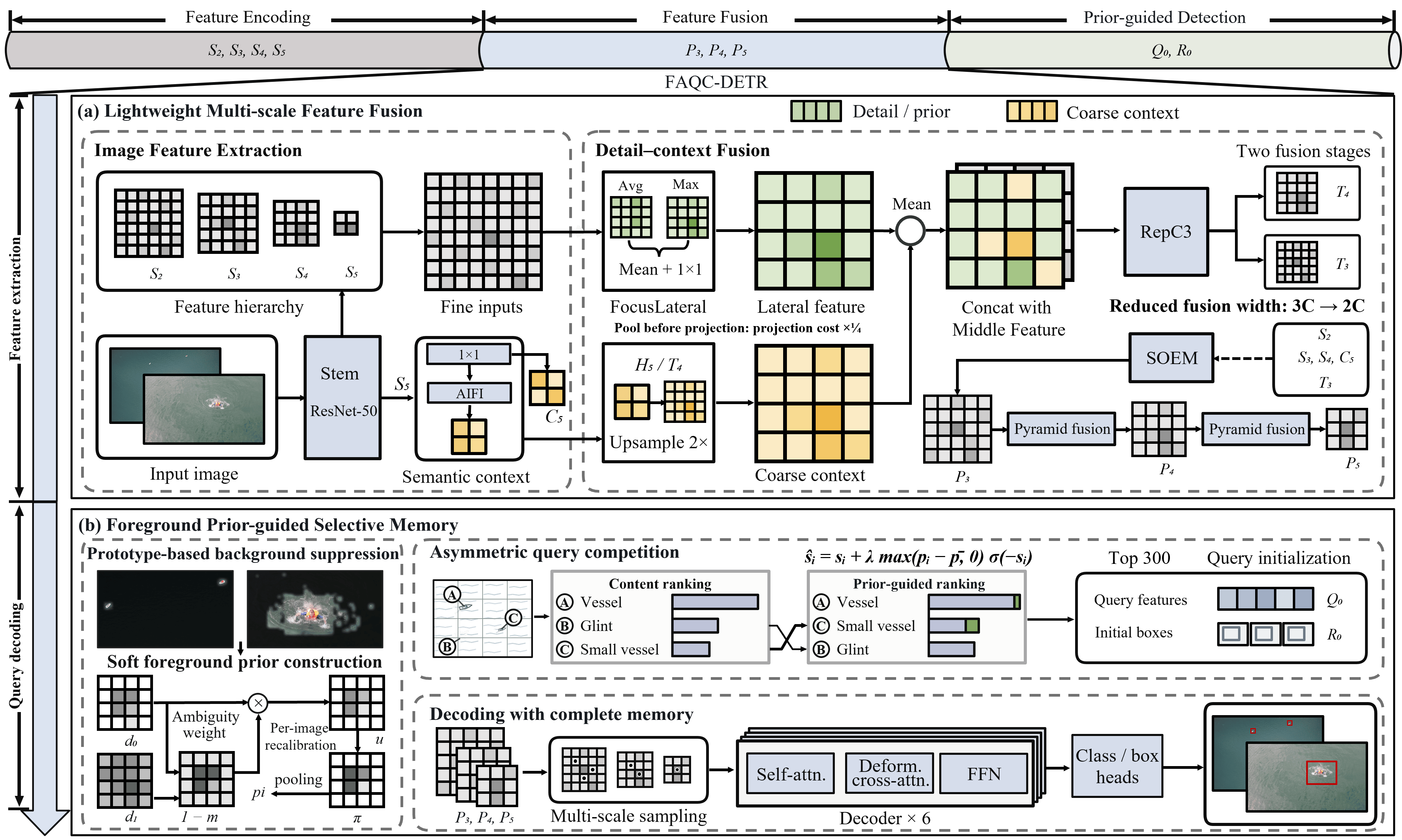}
	\caption{Overview of FAQC-DETR. (a) Lightweight multi-scale feature fusion. (b) Foreground prior-guided query competition with prior construction and asymmetric query competition.}
	\label{overview}
\end{figure*}

Fig.~\ref{overview} shows the FAQC-DETR architecture, which formulates spatial focusing as competition among $N$ memory tokens for $N_q=300$ query slots. The visual path encodes the input image $I$ into a complete multi-scale feature memory. In parallel, an independent prior path constructs a soft foreground prior $\pi$ from background prototypes and max-pools it into one scalar $p_i$ per token. The two paths meet only at query selection, where the prior adjusts each token's content score $s_i$ in the ranking: the $N_q$ highest-ranked tokens initialize the queries; meanwhile, the complete memory remains available to the decoder and objects missed by the prior retain their content scores.

\subsection{Prototype-Based Background Suppression}

The water surface occupies most of an aerial maritime image and varies over a limited range of appearances, so its background appearance admits a compact summary. FAQC-DETR describes it with prototypes and decides where an object may lie by prototype matching rather than image-level segmentation, following memory-bank methods that represent normal appearance compactly \cite{Roth2022PatchCore}.

The background network is a lightweight encoder--decoder. An embedding head produces a low-dimensional embedding at stride 4, normalized as $\mathbf{e}(x)=\phi(x)/\lVert\phi(x)\rVert_2$; two full-resolution heads predict a foreground probability $f(x)$ and a background probability $b(x)$. A compact set of background prototypes $\{v_k\}_{k=1}^{K}$ with unit norm and radius $r_k$ summarizes safe-background embeddings. The background network is trained separately on ground-truth masks with foreground, background, and prototype losses; safe-background embeddings are those outside a scale-aware margin around each object, prototypes are $k$-means centroids with radii from their clusters, $K$ is selected on the validation set, and the auxiliary memory is built from rare clusters. The detector is then trained with the resulting masks. The background membership of an embedding is measured by radius-normalized matching,
\begin{equation}
\hat{b}(x)=\max_{k}\sigma\!\left(\frac{\mathbf{e}(x)^{\top}v_k-(1-r_k)}{r_k+\tau}\right)
\end{equation}
where $\sigma$ is the logistic sigmoid and $\tau$ a temperature. The radius replaces a global threshold: a tight cluster produces a sharp boundary, a dispersed one a wider transition, so the decision adapts to how densely each background cluster is populated.

Prototype evidence and the background head are combined as $c_0(x)=\alpha b(x)+(1-\alpha)\hat{b}(x)$, so a supervised background head and a non-parametric prototype term correct each other. Moreover, for background appearances rare among deployment prototypes, such as harbors or breaking waves, this auxiliary memory is consulted on demand. A per-image complexity score $\kappa=\beta\,(1-\overline{\hat{b}})+(1-\beta)\,\overline{4b(1-b)}$ combines the prototype residual with the mean uncertainty of the background head. When $\kappa$ exceeds $\kappa_0$, the embedding map is average-pooled to a coarse grid and matched against the auxiliary memory, whose maximum response $\mu(x)$ is converted into memory evidence and added with weight $w_m$:
\begin{equation}
c(x)=\mathrm{clip}\!\left(c_0(x)+\mathbf{1}\{\kappa>\kappa_0\}\,w_m\,\sigma\!\left(\frac{\mu(x)-\tau_m}{T}\right),0,1\right)
\end{equation}
where $\tau_m$ is a similarity threshold and $T$ the network temperature. Retrieval is conditional: images with $\kappa\le\kappa_0$ skip this step. The auxiliary memory concerns background appearance only; it is distinct from the decoder feature memory and never reaches the detector.

A position is suppressed only if
\begin{equation}
f(x)<\tau_f \quad\text{and}\quad c(x)-f(x)\ge\delta
\end{equation}
with $\tau_f$ a foreground veto threshold and $\delta$ an uncertainty margin. The first condition is a high-recall veto: wherever the supervised foreground head finds object evidence, suppression is forbidden. The second condition requires background confidence to exceed foreground probability by a clear margin, so a weak foreground trace or inconclusive comparison favors retention. Deletion is therefore the exception: a false retention costs computation, whereas a false deletion can remove the object's prior evidence for the remainder of the pipeline.

Before the candidate region is defined, the suppression map is regularized. Eight-connected components are extracted and small ones discarded; each remaining component receives a robust mean of $f$, and its bounding rectangle is expanded about its center by a confidence-dependent factor while preserving the aspect ratio. The union of the expanded rectangles is the candidate region. This region limits only where the prior is defined; the detector receives the original image, with no pixel replaced, cropped, or filled. Inside the candidate region, prototype distances become continuous prior evidence; outside it, the prior is zero. Suppression errors therefore affect the prior, not the image.

\subsection{Soft Foreground Prior Construction}\label{ablation1}

Suppression determines where an object may be, but not how strongly each retained cell resembles one. Inside the candidate region, embeddings near a real object lie far from every background prototype, whereas water texture that escaped suppression remains closer to some; the prior preserves this difference rather than collapsing the region into a binary mask. The score is therefore class-agnostic: it measures how poorly the background explains a cell.

Let $s_{(1)}(x)\ge s_{(2)}(x)$ be the largest and second-largest cosine similarities between $\mathbf{e}(x)$ and the prototypes, and let
\begin{equation}
d_0(x)=1-s_{(1)}(x)
\end{equation}
\begin{equation}
	d_1(x)=1-s_{(2)}(x)
\end{equation}
be the corresponding distances, ordered so that $d_1\ge d_0$. A large $d_0$ indicates a cell far from all prototypes, whereas the distance gap indicates how decisively the nearest is matched. With the relative distance gap
\begin{equation}
m(x)=\frac{d_1(x)-d_0(x)}{d_0(x)+d_1(x)+\epsilon}
\end{equation}
\begin{equation}
	u(x)=d_0(x)\left(1-m(x)\right)
\end{equation}
where $\epsilon$ is a small constant, the score $u$ vanishes at $d_0=0$, grows with $d_0$, and is discounted when the nearest prototype matches unambiguously. Normalizing by the distance sum makes the gap robust to illumination and turbidity, which shift absolute distances but barely change their ratio. When $d_0\approx d_1$, $m\approx0$ and the evidence is retained at full strength; when $d_1\gg d_0$, $m\approx1$ and the claim is discounted.

The prior is sampled on a sparse grid rather than at every pixel. A cell is emitted if any pixel in its block is a candidate, so a small object cannot vanish between samples; $d_0$, $d_1$, and $m$ are read at the block center. Unsampled cells are filled by local maximum propagation, so scores are never weakened and no low-confidence halo appears.

Each image is then recalibrated: scores are min--max normalized over the retained cells, mapped to a plateau range, and stored with background at zero as $\pi_0$. If the $p$-th percentile is zero, $\pi\equiv0$; otherwise, subtracting the plateau $\eta$ and dividing by a high image percentile gives
\begin{equation}
\pi(x)=\mathrm{clip}\!\left(\frac{\pi_0(x)-\eta}{(1-\eta)\,q_p},0,1\right)
\end{equation}
where $q_p$ is the $p$-th percentile of $(\pi_0-\eta)/(1-\eta)$ over the image. Because foreground occupies only a small fraction of a maritime image, $p$ is set close to one, so that this percentile falls in the upper tail of the score distribution and stretches the residual so that the strongest pixels saturate. Moreover, per-image recalibration makes prior values comparable across illumination and exposure.

At each memory level, token $i$ receives
\begin{equation}
p_i=\max_{x\in\Omega_i}\pi(x)
\end{equation}
where $\Omega_i$ is the image region covered by token $i$. Max pooling prevents area averaging from diluting a small object by surrounding water. The priors of the three levels are concatenated into $\mathbf{p}\in[0,1]^{N}$ for query competition.

\subsection{Lightweight Multi-Scale Feature Fusion}

% 【写作逻辑】转入与先验构建并行的视觉特征路径。由于解码器需要保留全图信息，先分析细尺度特征投影与重复拼接的计算开销，再说明如何在维持空间覆盖的条件下精简融合过程。

% 【写作内容】分别说明平均池化与最大池化如何在通道投影前聚合细尺度特征，以及尺度对齐后如何保留一路特征并融合其余输入。对比两处融合节点的输入来源、输出通道数和理论计算量。

% 【参考资料】精读模块目录 block.py 第676行起的 FocusLateral、FocusFusion，并对照配置目录 Focus_A.yaml 与 OWRT_reference.yaml 中第13、18号节点。略读同文件的 Msfc 和网络目录 tasks.py 的通道解析，确认三路输入之间的关系。

While the prior is constructed, the detector must still receive a complete scene description. Two costs dominate fusion: finest-resolution projections cover the most positions, and three-way concatenation spends channels on redundant evidence.

A lateral connection recovers a fine backbone map and projects it to the fusion width $C$. Rather than projecting at the input resolution, FAQC-DETR averages the mean and maximum of each $2\times2$ neighborhood and applies the $1\times1$ projection:
\begin{equation}
X_{\mathrm{lat}}=W_{1\times1}\left[\tfrac{1}{2}\left(\mathrm{AvgPool}_{2}(F)+\mathrm{MaxPool}_{2}(F)\right)\right]
\end{equation}
Average pooling suppresses isolated high-frequency noise, whereas max pooling preserves a small object whose response occupies only a few pixels; either alone would lose information. Therefore, projecting after aggregation reduces the projection cost to one quarter of that at the input resolution, so the finest level enters fusion at full coverage, and the lateral already matches the fusion grid.

Fusion merges three inputs on the middle grid: the middle map is retained, while the fine and coarse maps are aligned to its grid and, as neighboring resolutions of the same pyramid path, averaged into one branch:
\begin{equation}
F_{\mathrm{out}}=\left[F_m,\ \tfrac{1}{2}\left(\tilde{F}_f+\tilde{F}_c\right)\right]
\end{equation}
where $\tilde{F}_f$ is aggregated by adaptive average and maximum pooling and $\tilde{F}_c$ is enlarged by nearest interpolation. This reduces the fused width from $3C$ to $2C$, i.e., from 768 to 512 channels at $C=256$, and the following RepC3 block receives one third fewer input channels; the reference neck instead concatenates all three inputs \cite{Ma2025OWRTDETR}. Moreover, each RepC3 block repeats its internal unit twice instead of three times, reducing neck depth and inference cost beyond the channel-width reduction above. The two fusion stages produce three maps at strides 8, 16, and 32, each with 256 channels, together forming the complete multi-scale feature memory. No spatial position is discarded, so the decoder can refine a query anywhere.

\subsection{Prior-Guided Asymmetric Query Competition}\label{ablation2}

The two paths converge in the initial query selection. Let $\mathbf{z}_i\in\mathbb{R}^{n_c}$ be the class logits of token $i$ and $s_i=\max_{c}z_{i,c}$ its content score, following the query-selection rule of RT-DETR \cite{Zhao2024RTDETR}. Scoring-based token selection also underlies sparse DETRs \cite{Roh2022SparseDETR}, which update only the selected tokens; FAQC-DETR instead retains the full memory. With the prior mean $\bar{p}=N^{-1}\sum_{i}p_i$ over all memory tokens and the positive prior evidence $e_i=\max(p_i-\bar{p},0)$, tokens are ranked by
\begin{equation}
\hat{s}_i=s_i+\lambda\,e_i\,\sigma(-s_i)
\end{equation}
where $\lambda$ is the prior gain coefficient, and the $N_q$ highest-scoring valid tokens become the initial queries.

The rule addresses the three failure modes of a prior---missed objects, clutter detections, and an absent prior---through one principle: the prior adds only bounded positive evidence, weighted by visual weakness. Because $e_i=0$ below the mean, a below-mean prior contributes nothing to the score; however, tokens above the mean can gain by up to $\lambda$, so a missed object keeps its content score but may still drop in the ranking. This asymmetry matches the error structure of a background network, which errs mainly by assigning sea foam, spray, or specular reflection foreground-like appearance; such errors already attract high prior values, whereas penalizing low values would demote the weak objects the prior is meant to help.

The update is non-negative and bounded: a prior error leaves a token's score unchanged or raises it. Because $e_i\le 1$ and $\sigma(-s_i)<1$, the gain remains below $\lambda$ and decreases with visual confidence, so the prior can reorder tokens within a bounded band but cannot lift a weak token over an arbitrarily stronger one. For sea foam and specular reflections, the prior can affect selection only if their content score is already near the selection boundary, whereas a weakly responding object may gain enough to cross it. The prior therefore mainly reorders tokens near the selection boundary and rarely changes confidently ranked detections. With no prior, a constant $p_i=\bar{p}$ gives $e_i=0$ and $\hat{s}_i=s_i$, so the ranking reduces to the content-only rule. In short, the prior can promote near-boundary tokens but cannot lower a token's score or create one.

All valid tokens compete for the same $N_q$ slots: there is no partition between prior- and content-selected tokens and no reserved subset, so the prior only reorders the competition. The selected tokens provide the initial queries, whose reference boxes follow by applying the box head to the selected features and adding the selected anchors. The decoder then refines the queries against the complete memory: all $N$ tokens remain available, and their values are not reweighted. Selection therefore initializes queries without restricting them: an object missed by the prior remains eligible on visual evidence alone; whether it is selected depends on its content rank, possibly aided by the bounded gain. The design therefore removes the systematic loss of evidence rather than guaranteeing recall.

\section{Experiments and Results}\label{experiment}
\begin{table*}[ht]
	\centering\caption{Model Configurations and Complexity of FAQC-DETR and Compared Methods}
	\label{iteration}
	\rowcolors{2}{gray!12}{white}
	\begin{tabular}{ccccccc}
		\toprule[1.5pt]
		\textbf{Method} & \textbf{Backbone} & \textbf{Release Time} & \textbf{Epoch} & \textbf{Rationale for Epoch Selection} & \textbf{Parameter (M)} & \textbf{GFLOPs}\\ \hline
		
		OWRT-DETR \cite{Ma2025OWRTDETR}&  ResNet-50 & 2025 & 100 & \cite{Ma2025OWRTDETR} & 44.29 & 156.16\\
		YOLO26X \cite{jocher2026yolo26}& \textbackslash & 2026 & 200 & \cite{yoo2026copy} & 55.64 & 193.37\\
		YOLO26S \cite{jocher2026yolo26}& \textbackslash & 2026 & 200 & \cite{chen2026channel} & 9.47 & 20.76\\
		YOLO10X \cite{wang2024yolov10}& \textbackslash & 2024 & 200 & \cite{Mousa2025YOLOv10BrainTumor} &31.67 &171.18 \\
		YOLO11X \cite{jocher2024yolo11}& \textbackslash & 2024 & 200 & \cite{Ma2025OWRTDETR}  &56.88  &195.47\\
		H-DETR \cite{jia2023hdetr}& ResNet-50 & 2023 & 36 & \cite{jia2023hdetr} & 47.79 & 343.38\\
		RT-DETR \cite{Zhao2024RTDETR}& ResNet-50 & 2024 & 72 & \cite{Ma2025OWRTDETR} & 42.73 & 136.92\\
		VMINet \cite{zhang2025vminet}& VMI-SA & 2025 & 36 & \(18 > 12\) (recommended in \cite{zhang2025vminet}) & 49.12 & 194.60 \\
		DINO \cite{zhang2023dino}& ResNet-50 & 2023 & 18 & \(18 > 12\) (recommended in \cite{Ma2025OWRTDETR}) & 46.82 & 239.00\\
		
		\hiderowcolors
		\hline
		\multirow{2}{*}{\textbf{FAQC-DETR (Ours)}}
		& \multirow{2}{*}{ResNet-50}
		& \multirow{2}{*}{\textbackslash}
		& 100
		& \multirow{2}{*}{\textbackslash}
		& \multirow{2}{*}{41.40}
		& \multirow{2}{*}{137.09}\\
		& & & 150 & & &\\
		\bottomrule[1.5pt]
	\end{tabular}
\end{table*}

\subsection{Dataset-Based Evaluation}
We evaluate FAQC-DETR on SeaDronesSee~\cite{Varga2022SeaDronesSee} and TinyWOD~\cite{Xu2026TinyWOD}, two representative MSOD datasets, through comparison experiments and an ablation study.

\subsubsection{Datasets}
SeaDronesSee~\cite{Varga2022SeaDronesSee} is a widely recognized public dataset for detecting and tracking people and related small objects in unmanned aerial vehicle (UAV) images of open water. We use the compressed version of SeaDronesSee ODv2~\cite{Varga2022SeaDronesSee}, which contains 14,227 high-resolution images captured at various flight altitudes and viewing angles under different sea conditions. This diversity makes the dataset well suited to evaluating detection across a wide range of scenes.

TinyWOD~\cite{Xu2026TinyWOD} is the most recent dataset for tiny-object detection in high-altitude search and rescue over open water. It contains 11,359 images with 19,505 annotated objects, 99.75\% of which qualify as small under COCO criteria. The equivalent side length averages only 12.7 pixels and is below 15 pixels for 76.96\% of the objects. With the highest tiny-object proportion among commonly used open-water detection datasets, TinyWOD~\cite{Xu2026TinyWOD} is therefore well suited to evaluating detection when objects occupy only a few pixels in long-range images.

\subsubsection{Comparison Methods}
We compare FAQC-DETR with nine representative methods: OWRT-DETR~\cite{Ma2025OWRTDETR}, YOLO26S and YOLO26X~\cite{jocher2026yolo26}, YOLO10X~\cite{wang2024yolov10}, YOLO11X~\cite{jocher2024yolo11}, H-Deformable-DETR (H-DETR)~\cite{jia2023hdetr}, RT-DETR~\cite{Zhao2024RTDETR}, Visual Mamba-based Image Network (VMINet)~\cite{zhang2025vminet}, and DINO-4scale (DINO)~\cite{zhang2023dino}. These methods are comparable to FAQC-DETR in model size and span mainstream detection frameworks, with seven published in just the past three years (2024-2026).

\subsubsection{Evaluation Metrics}
Following OWRT-DETR~\cite{Ma2025OWRTDETR}, a state-of-the-art MSOD method, we adopt $Precision$, $Recall$, $AP_{50}$, $mAP_{50-95}$, and $mAP^{s}_{50-95}$. $Precision$ and $Recall$ are the fractions of predictions and ground-truth objects correctly matched, respectively. Both are reported at the F1-optimal confidence threshold. $AP_{50}$ denotes average precision at an intersection over union (IoU) threshold of 0.50. $mAP_{50-95}$ averages AP across categories and IoU thresholds from 0.50 to 0.95 in 0.05 increments, and $mAP^{s}_{50-95}$ applies the same computation to small objects only.

\subsubsection{Experimental Setup}

All experiments are conducted on a workstation with an AMD Ryzen 9 9950X processor (16 cores, 32 threads), an NVIDIA GeForce RTX 5090 GPU (32 GB), and 48 GB of DDR5-6000 RAM, running 64-bit Windows 10 Professional and Python 3.11.4.

FAQC-DETR is trained from scratch with the AdamW optimizer and evaluated after 100 and 150 epochs with an input resolution of $640\times640$, a batch size of 8, and an initial learning rate of $10^{-4}$. The soft foreground prior is recalibrated by its 99th percentile in each image and then used for initial query selection. The number of queries $N_q$ and the prior gain coefficient $\lambda$ are set to 300 and 0.25, respectively. During training, the entire foreground prior of each image is dropped with probability 10\% to reduce over-reliance on the prior. Further details are available in the open-source code~\cite{crossdomainrobot2026fpsdetr}.

Each comparison method uses its recommended configuration, so no method is handicapped by an untuned setup. Table~\ref{iteration} summarizes the training epochs and key characteristics of all methods. 
FAQC-DETR has fewer parameters and requires less computation than most competing methods. It also outperforms OWRT-DETR~\cite{Ma2025OWRTDETR}, one of the best-performing DETR-based methods for MSOD to date.

\subsubsection{Results on SeaDronesSee}

\begin{figure*}[htbp]
	\centering
	\includegraphics[width=1\linewidth]{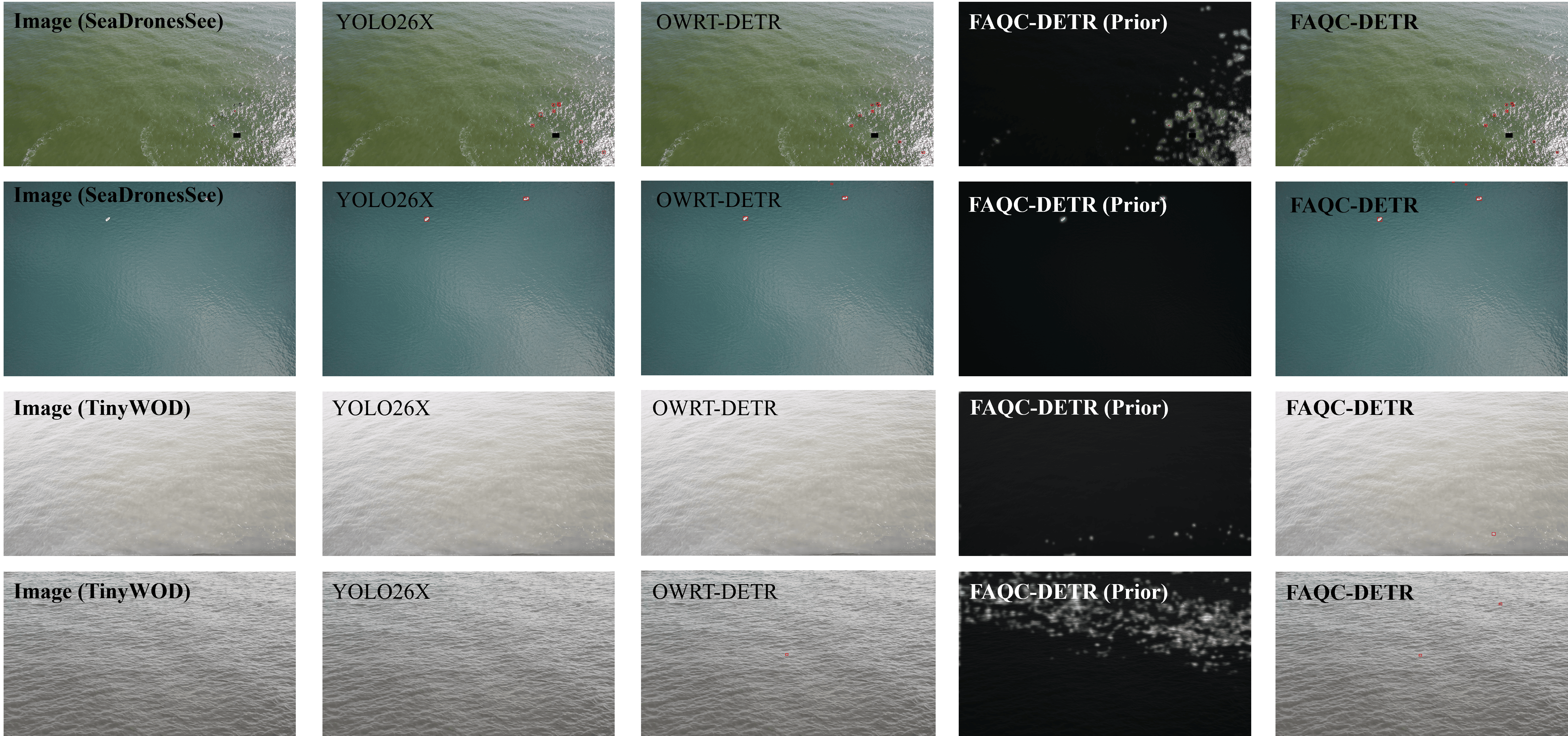}
	\caption{Comparison on SeaDronesSee~\cite{Varga2022SeaDronesSee} and TinyWOD~\cite{Xu2026TinyWOD}. The prior column shows the soft foreground prior of FAQC-DETR.}
	\label{simulationresults}
\end{figure*}

We use the official SeaDronesSee validation split~\cite{Varga2022SeaDronesSee} without modification and conduct five independent runs per method with different seeds to evaluate stability. Table~\ref{SDSresults} reports the minimum and maximum of each metric over these runs. After 150 epochs, FAQC-DETR achieves an $mAP^{s}_{50-95}$ of 43.9\%--46.5\%, consistently outperforming OWRT-DETR~\cite{Ma2025OWRTDETR} and matching YOLO26X~\cite{jocher2026yolo26} . Across the five runs, even its lowest Recall, $AP_{50}$, and $mAP_{50-95}$ exceed the highest YOLO26X~\cite{jocher2026yolo26} values by 1.4, 1.7, and 4.1 percentage points, respectively. Moreover, these improvements are achieved with 25.6\% fewer parameters and 29.1\% fewer floating-point operations (Table~\ref{iteration}), supporting deployment on resource-constrained UAV platforms. Fig.~\ref{simulationresults} further shows the foreground prior and detection results of FAQC-DETR alongside OWRT-DETR~\cite{Ma2025OWRTDETR} and YOLO26X~\cite{jocher2026yolo26} on representative images.

Notably, for both YOLO26S and YOLO26X~\cite{jocher2026yolo26}, the $mAP^{s}_{50-95}$ slightly exceeds the$mAP_{50-95}$. This is because these two metrics are computed from separate precision-recall curves. Missed detections of larger objects can reduce overall recall and thus lower overall mAP without affecting small-object mAP. Sun et al.~\cite{Sun2021DSDet} also reported this similar phenomenon.

\begin{table*}[htbp]
	\centering
	\caption{Comparison of Different Methods on SeaDronesSee~\cite{Varga2022SeaDronesSee}. Raw Data for Each Run Are Available in  \cite{crossdomainrobot2026fpsdetr}.}
	\label{SDSresults}
	
	\setlength{\tabcolsep}{4pt}
	\renewcommand{\arraystretch}{1.3}
	
	\begin{tabular}{ccccccc}
		\toprule[1.5pt]
		\textbf{Method}
		& \textbf{Precision}
		& \textbf{Recall}
		& \textbf{AP\textsubscript{50}}
		& \textbf{mAP\textsubscript{50--95}}
		& \textbf{mAP\textsuperscript{s}\textsubscript{50--95}}
		& \textbf{PeakAllocated-GB} \\
		\midrule
		
		OWRT-DETR \cite{Ma2025OWRTDETR}
		& (0.893, 0.916)
		& (0.776, 0.811)
		& (0.799, 0.824)
		& (0.451, 0.477)
		& (0.378, 0.396)
		& 2.723 \\
		
		\rowcolor{gray!12}
		YOLO26X \cite{jocher2026yolo26}
		& (0.883, 0.898)
		& (0.727, 0.765)
		& (0.755, 0.797)
		& (0.449, 0.456)
		& (0.456, 0.462)
		& 2.233 \\
		
		YOLO26S \cite{jocher2026yolo26}
		& (0.815, 0.875)
		& (0.632, 0.714)
		& (0.690, 0.746)
		& (0.390, 0.420)
		& (0.390, 0.429)
		& 0.523 \\
		
		\rowcolor{gray!12}
		YOLO10X \cite{wang2024yolov10}
		& (0.843, 0.878)
		& (0.702, 0.728)
		& (0.711, 0.736)
		& (0.408, 0.423)
		& (0.328, 0.336)
		& 0.991 \\
		
		YOLO11X \cite{jocher2024yolo11}
		& (0.847, 0.881)
		& (0.669, 0.689)
		& (0.693, 0.711)
		& (0.397, 0.397)
		& (0.309, 0.322)
		& 1.515 \\
		
		\rowcolor{gray!12}
		H-DETR \cite{jia2023hdetr}
		& (0.865, 0.878)
		& (0.839, 0.846)
		& (0.785, 0.809)
		& (0.429, 0.452)
		& (0.355, 0.383)
		& 19.750 \\
		
		RT-DETR \cite{Zhao2024RTDETR}
		& (0.859, 0.891)
		& (0.764, 0.850)
		& (0.805, 0.851)
		& (0.422, 0.487)
		& (0.345, 0.421)
		& 1.843 \\
		
		\rowcolor{gray!12}
		VMINet \cite{zhang2025vminet}
		& (0.832, 0.855)
		& (0.751, 0.771)
		& (0.687, 0.718)
		& (0.366, 0.381)
		& (0.269, 0.328)
		& 4.094 \\
		
		DINO \cite{zhang2023dino}
		& (0.832, 0.864)
		& (0.689, 0.768)
		& (0.706, 0.765)
		& (0.370, 0.397)
		& (0.259, 0.370)
		& 3.637 \\
		
		\rowcolor{gray!12}
		\hline
		\makecell{\textbf{FAQC-DETR (Epoch=100)}}
		& (0.880, 0.932)
		& (0.779, 0.813)
		& (0.813, 0.826)
		& (0.489, 0.500)
		& (0.434, 0.453)
		& 2.736 \\
		
		\makecell{\textbf{FAQC-DETR (Epoch=150)}}
		& (0.878, \textbf{0.936})
		& (0.779, \textbf{0.828})
		& (0.814, \textbf{0.835})
		& (0.497, \textbf{0.509})
		& (0.439, \textbf{0.465})
		& 2.785 \\
		
		\bottomrule[1.5pt]
	\end{tabular}
\end{table*}

\subsubsection{Results on TinyWOD}

\begin{table*}[htbp]
	\centering
	\caption{Comparison of Different Methods on TinyWOD~\cite{Xu2026TinyWOD}. Raw Data for Each Run Are Available in  \cite{crossdomainrobot2026fpsdetr}.}
	\label{TinyWODresults}
	
	\setlength{\tabcolsep}{4pt}
	\renewcommand{\arraystretch}{1.3}
	
	\rowcolors{2}{gray!12}{white}
	
	\newsavebox{\TinyWODtablebox}
	\begin{lrbox}{\TinyWODtablebox}
		\begin{tabular}{ccccccc}
			\toprule[1.5pt]
			\textbf{Method}
			& \textbf{Precision}
			& \textbf{Recall}
			& \textbf{AP\textsubscript{50}}
			& \textbf{mAP\textsubscript{50--95}}
			& \textbf{mAP\textsuperscript{s}\textsubscript{50--95}}
			& \textbf{PeakAllocated-GB} \\
			\midrule
			
			OWRT-DETR \cite{Ma2025OWRTDETR}
			& (0.855, 0.899)
			& (0.753, 0.774)
			& (0.798, 0.831)
			& (0.497, 0.525)
			& (0.496, 0.524)
			& 3.254 \\
			
			YOLO26X \cite{jocher2026yolo26}
			& (0.847, 0.903)
			& (0.655, 0.751)
			& (0.719, 0.771)
			& (0.418, 0.450)
			& (0.418, 0.450)
			& 2.233 \\
			
			YOLO26S \cite{jocher2026yolo26}
			& (0.799, 0.841)
			& (0.633, 0.750)
			& (0.690, 0.779)
			& (0.355, 0.403)
			& (0.355, 0.403)
			& 0.653 \\
			
			YOLO10X \cite{wang2024yolov10}
			& 0& 0&0 &0 &0 &$\backslash$ \\
			
			YOLO11X \cite{jocher2024yolo11}
			&0 &0 &0 &0 &0 &$\backslash$ \\
			
			H-DETR \cite{jia2023hdetr}
			& (0.862, 0.892)
			& (0.768, 0.792)
			& (0.757, 0.788)
			& (0.407, 0.431)
			& (0.407, 0.430)
			& 19.750 \\
			
			RT-DETR \cite{Zhao2024RTDETR}
			& (0.848, 0.875)
			& (0.755, \textbf{0.793})
			& (0.806, 0.820)
			& (0.414, 0.423)
			& (0.413, 0.422)
			& 2.442 \\
			
			VMINet \cite{zhang2025vminet}
			& (0.696, 0.717)
			& (0.502, 0.556)
			& (0.536, 0.587)
			& (0.244, 0.282)
			& (0.243, 0.281)
			& 4.776 \\
			
			DINO \cite{zhang2023dino}
			& (0.829, 0.855)
			& (0.671, 0.706)
			& (0.683, 0.712)
			& (0.356, 0.383)
			& (0.356, 0.383)
			& 2.824 \\
			\hline
			\textbf{FAQC-DETR (Epoch=100)}
			& (0.877, 0.900)
			& (0.765, 0.786)
			& (0.821, 0.834)
			& (0.524, 0.535)
			& (0.523, 0.535)
			& 3.326 \\
			
			\textbf{FAQC-DETR (Epoch=150) [New SOTA]}
			& (0.888, \textbf{0.908})
			& (0.773, \textbf{0.793})
			& (0.831, \textbf{0.841})
			& (0.534, \textbf{0.544})
			& (0.533, \textbf{0.544})
			& 3.513 \\
			
			\bottomrule[1.5pt]
		\end{tabular}
	\end{lrbox}
	\usebox{\TinyWODtablebox}
	\par\smallskip
	\begin{minipage}{\wd\TinyWODtablebox}
		\scriptsize
		Note: TinyWOD~\cite{Xu2026TinyWOD} contains smaller objects and more background clutter
		than SeaDronesSee~\cite{Varga2022SeaDronesSee}. YOLO10X~\cite{wang2024yolov10} and YOLO11X~\cite{jocher2024yolo11} score zero on all five metrics under the same configuration as YOLO26X~\cite{jocher2026yolo26} and YOLO26S~\cite{jocher2026yolo26} (640$\times$640 input, batch size 8, mosaic 0, scale 0.5, and 200 epochs from scratch), with each training image resized to 640 pixels on its longer side while preserving the aspect ratio. At this resolution, the median short side of the ground-truth
		boxes is 3.7 pixels, whereas the initial P3 boxes predicted by YOLO10X~\cite{wang2024yolov10} and 	YOLO11X~\cite{jocher2024yolo11} measure approximately 120$\times$120 pixels. This scale mismatch likely limits the positive samples assigned using CIoU and hinders convergence. Similar findings have also been reported in previous studies, such as \cite{Lee2025GlassDetection}.
	\end{minipage}
\end{table*}

We use the official TinyWOD validation split~\cite{Xu2026TinyWOD} without modification and similarly conduct five independent runs per method with different seeds. Table~\ref{TinyWODresults} reports the results. After 150 epochs, even the lowest $mAP^{s}_{50-95}$ of FAQC-DETR exceeds the highest values of most comparison methods, and its advantages hold across the other metrics. Overall, the advantage of FAQC-DETR holds on TinyWOD~\cite{Xu2026TinyWOD}, whose stronger clutter, smaller objects, and higher tiny-object proportion make detection harder, and it achieves this accuracy with few parameters and low computational cost. When objects occupy only a few pixels, their features are easily obscured by clutter such as sea foam and specular reflections, weakening them in the competition for query slots. The foreground prior-guided method in Section~\ref{method} exploits object--water contrast to compensate for weak responses while retaining the complete feature memory to mitigate prior errors from clutter.
\subsubsection{Ablation Study}
\begin{figure}[htbp]
	\centering
	\includegraphics[width=.95\linewidth]{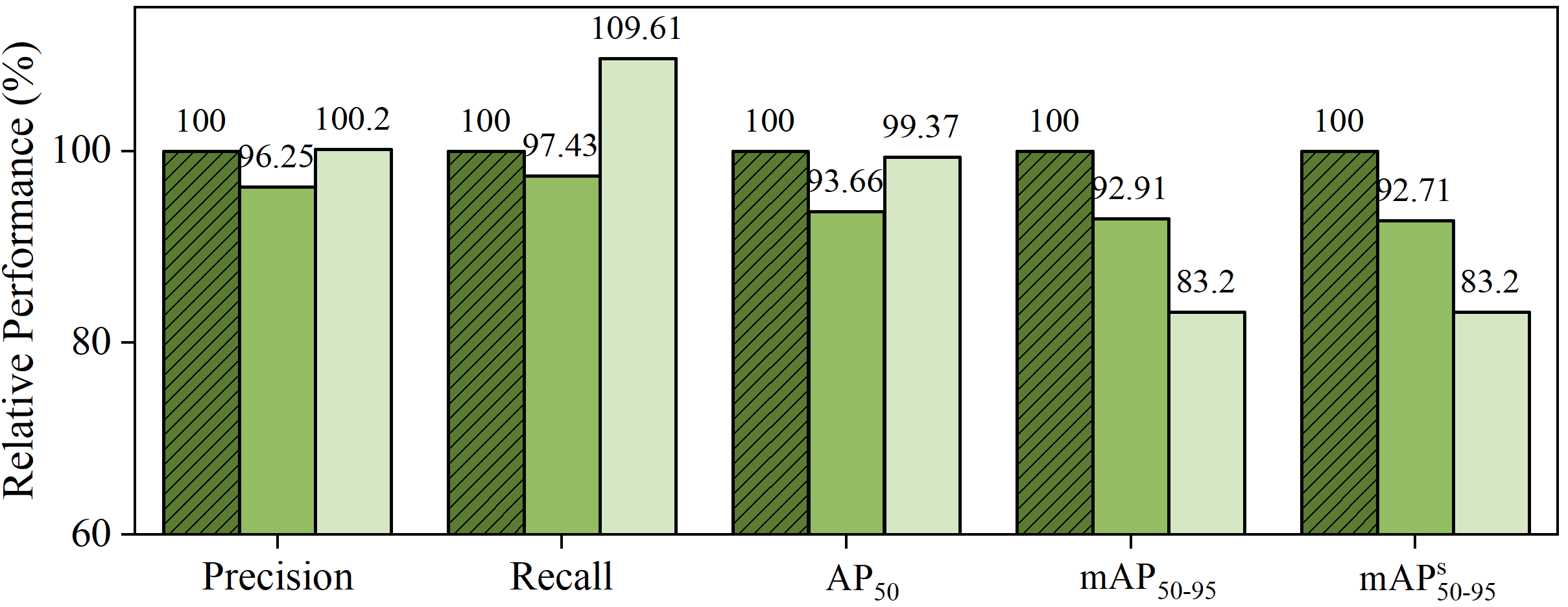}
	\caption{Ablation study.}
	\label{ablation}
\end{figure}

To identify the sources of these improvements, we incrementally ablate the components introduced in Sections \ref{ablation1} and \ref{ablation2}. In Fig.~\ref{ablation}, the darkest filled cylinders denote FAQC-DETR, while the lightest and intermediate cylinders denote the ablation of both components and that of only the component in Section \ref{ablation1}, respectively. Removing both components may increase $Precision$ and $Recall$ by preventing clutter with high prior scores from displacing genuine object candidates during query selection, while substantially degrading key detection metrics, particularly $mAP_{50-95}$ and $mAP^{s}_{50-95}$. These results demonstrate the effectiveness of the proposed components.

\subsection{Field Evaluation}

We validate the deployability of FAQC-DETR and demonstrate its practical effectiveness under field conditions with strong background clutter.

\subsubsection{Deployment Platform}
\begin{figure}[htbp]
	\centering
	\subfloat[]{
		\includegraphics[width=1\linewidth]{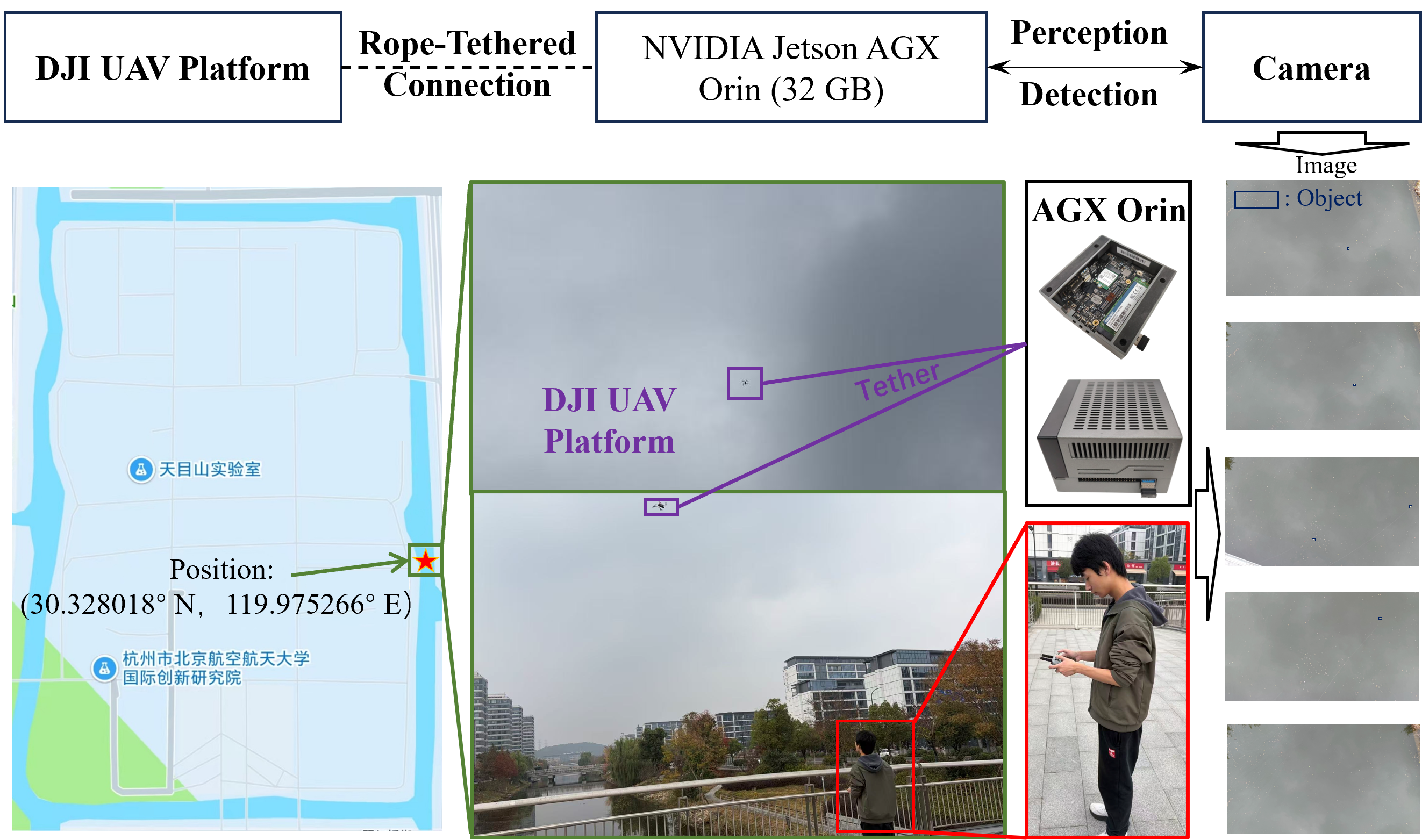}
		\label{fig:experimentalplatform}
	}
	\hfill
	\subfloat[]{
		\includegraphics[width=1\linewidth]{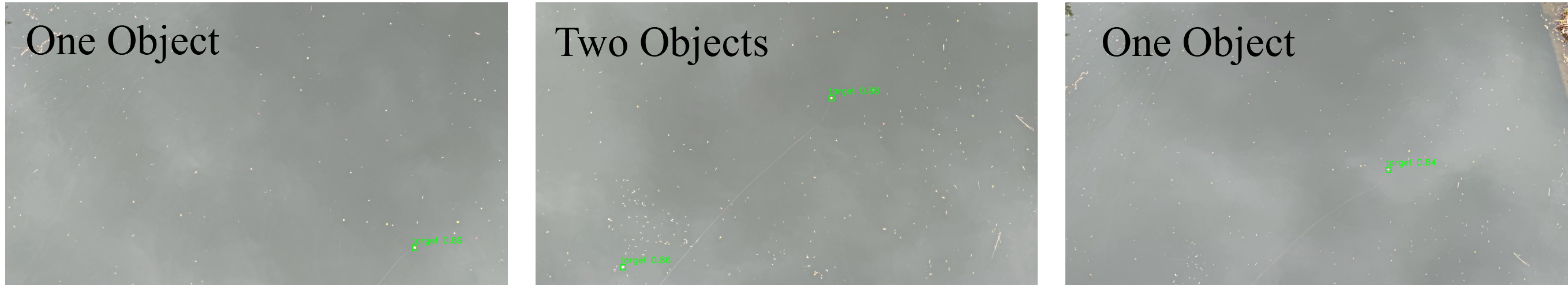}
		\label{fig:experimentresults}
	}
	\caption{Field Evaluation. (a) The detection pipeline starts by generating masks of the foreground prior in real time, then exports the dual-input FAQC-DETR model (RGB images and corresponding masks) to ONNX and converts it into a TensorRT engine. During inference, paired RGB images and masks are synchronously fed into the engine for real-time MSOD. (b) Detection examples.}
	\label{experimentalplatform}
\end{figure}

Following TinyWOD~\cite{Xu2026TinyWOD}, we proportionally scale down the swim rings to be detected and arrange the scene so that MSOD can be tested at low altitudes. We deploy FAQC-DETR on a Jetson AGX Orin (32 GB) platform. The hardware configuration and field data collection environment are shown in \hyperref[experimentalplatform]{Fig.~\ref*{experimentalplatform}(a)}.

%\begin{figure}[h]
%	\centering
%	\includegraphics[width=0.99\linewidth]{figure/experimentalplatform}
%	\caption{Hardware configuration and field data collection environment. The detection pipeline starts by generating masks of the foreground prior in real time on the Jetson AGX Orin, then exports the dual-input FAQC-DETR model (RGB images and corresponding masks) to ONNX and converts it into a TensorRT engine. During inference, paired RGB images and masks are synchronously fed into the engine for real-time object detection.}
%	\label{experimentalplatform}
%\end{figure}

\subsubsection{Test Results and Analysis}

Before the field trial, we record a 30-s video and sample it at 24 frames per second, producing 720 images. The field conditions differ substantially from SeaDronesSee~\cite{Varga2022SeaDronesSee} and TinyWOD~\cite{Xu2026TinyWOD}, particularly because of numerous distractors matching the object color. We therefore fine-tune the TinyWOD-trained model~\cite{Xu2026TinyWOD} on these 720 images for only 10 epochs to mitigate overfitting. The fine-tuned model is deployed on the Jetson AGX Orin for real-time detection (on a separate live video stream), with TensorRT accelerating inference.

The experiment covers three scenarios with zero, one, and two objects. The model detected the small objects in all three scenarios despite strong clutter. Moreover, the per-frame inference latency is approximately 26.03~ms (variance 12.11~ms$^2$), higher than the 2.76~ms mean measured in simulation but still within the real-time requirements of the field trial. The complete video is provided as Supplementary Material, and two example frames are shown in \hyperref[experimentalplatform]{Fig.~\ref*{experimentalplatform}(b)}.

\section{Conclusion}\label{conclusion}
We propose FAQC-DETR for MSOD in UAV imagery of open water. By matching embeddings against water-surface background prototypes, FAQC-DETR constructs a soft foreground prior that guides asymmetric query competition, improving the ranking of candidate locations for tiny objects with weak responses. Optimized multi-scale feature fusion reduces computational costs while preserving the full feature memory. FAQC-DETR outperforms state-of-the-art methods on SeaDronesSee~\cite{Varga2022SeaDronesSee} and TinyWOD~\cite{Xu2026TinyWOD} and demonstrates excellent practical utility and deployability in real-world scenarios. Future work will focus on improving cross-scene generalization.

\bibliographystyle{IEEEtran}
\bibliography{references}

\begin{IEEEbiography}[{\includegraphics[width=1in,height=1.15in,clip,keepaspectratio]{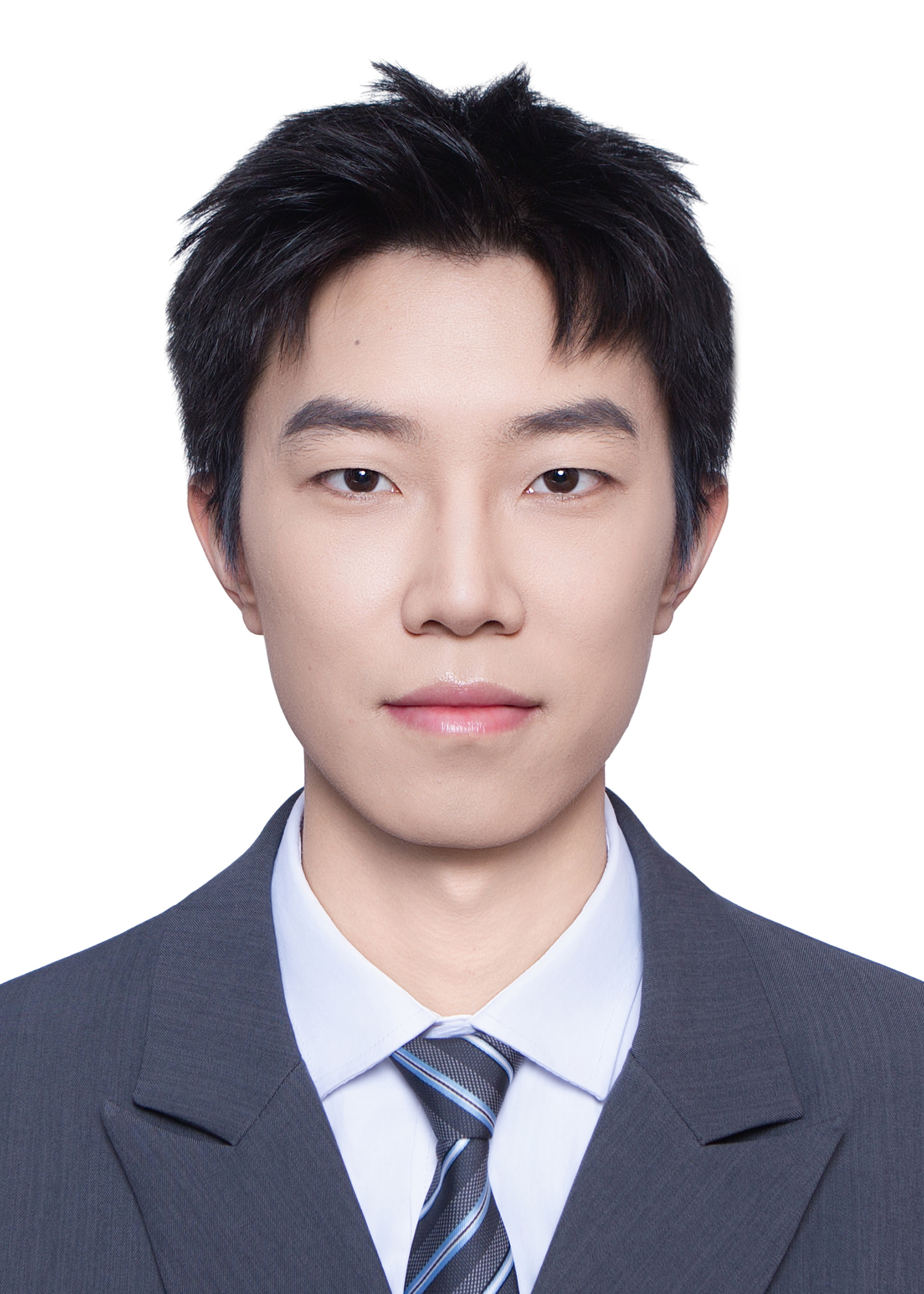}}]{Chenfei Hou}
	(Student Member, IEEE) received his B.S. degree from the Department of Vehicle Engineering, Lanzhou Jiaotong University, Lanzhou, China, in 2023. He is currently a Ph.D. student at Beihang University in Beijing, China, advised by Professor Hui Zhang, and has published multiple academic papers in the \textit{IEEE/ASME Transactions on Mechatronics}, \textit{IEEE Transactions on Vehicular Technology}, \textit{IEEE Transactions on Geoscience and Remote Sensing Letters}, and \textit{Communications Engineering}. His research is centered around field robotics and remote sensing. 
\end{IEEEbiography}

\begin{IEEEbiography}[{\includegraphics[width=1in,height=1.15in,clip,keepaspectratio]{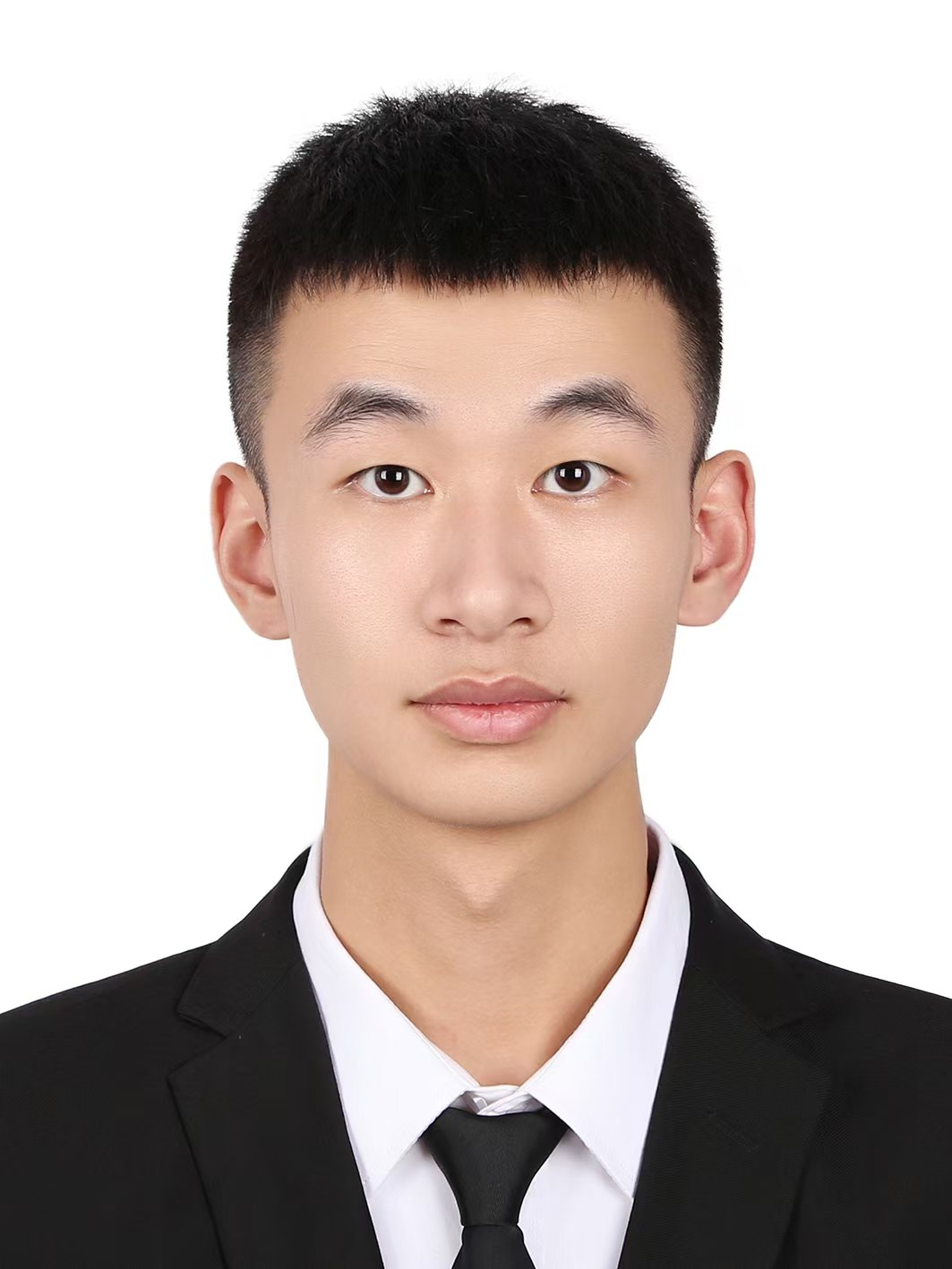}}]{Hui Xu}
	received his B.Mgt. degree in Big Data Management and Application from Beijing University of Chinese Medicine, Beijing, China, in 2025. He is currently an M.Eng. student at Beihang University, Beijing, China. His research interests focus on small-object detection and the application of diffusion models.
\end{IEEEbiography}

\begin{IEEEbiography}[{\includegraphics[width=1in,height=1.25in,clip,keepaspectratio]{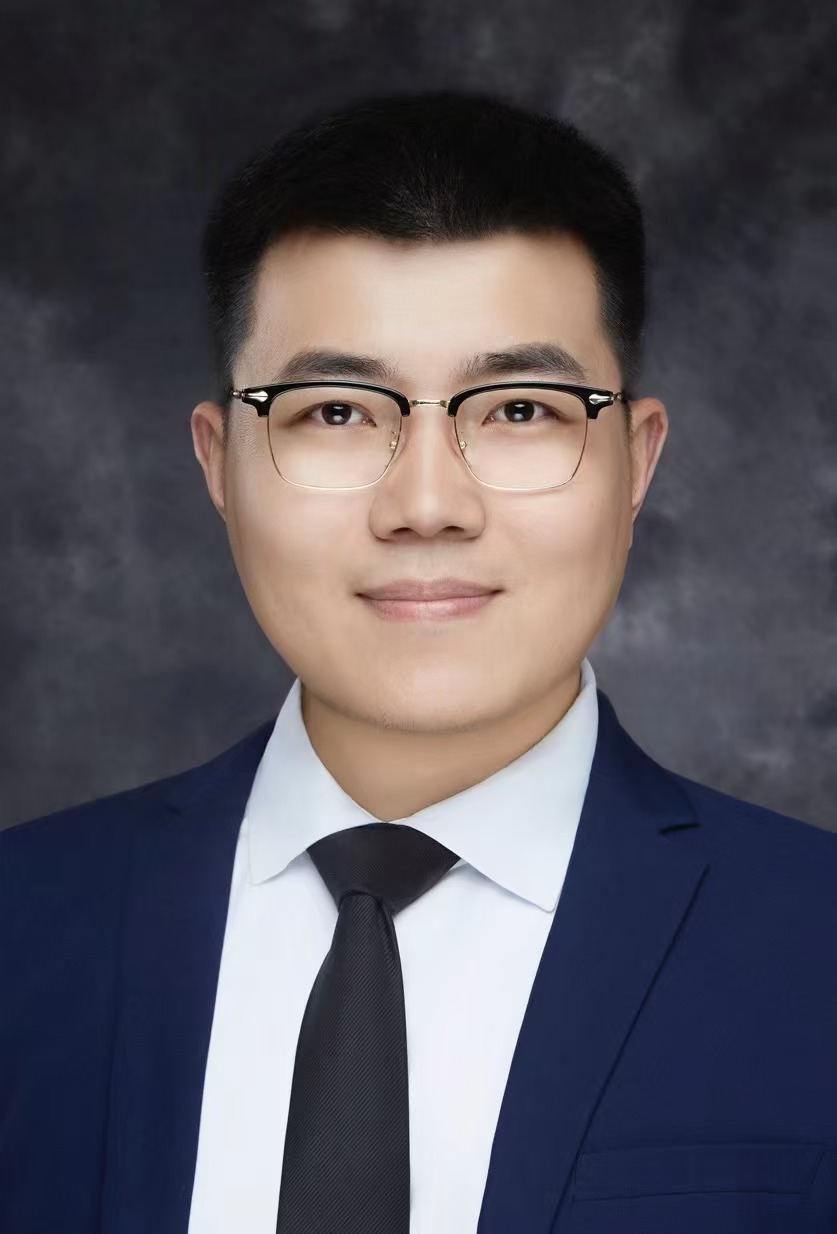}}]
	{Henglai Wei} (Member, IEEE) 
	received his B.S. and M.Sc. degrees in control theory from Northwestern Polytechnical University in 2014 and 2017, respectively. He 
	completed his Ph.D. in mechanical engineering at the University of Victoria, Canada, in 2022. He was a Research Fellow with the Department of Mechanical and Aerospace Engineering, Nanyang Technological University. 
	
	Currently, he is an Associate Professor at the School of Transportation Science and Engineering, Beihang University, China. His research interests include autonomous intelligent systems, secure and resilient control, as well as model predictive control.
\end{IEEEbiography}

\begin{IEEEbiography}[{\includegraphics[width=1in,height=1.25in,clip,keepaspectratio]{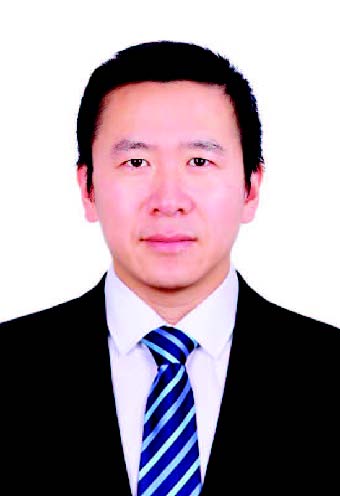}}]
	{Hui Zhang} (Fellow, IEEE) 
	received the Ph.D. degree in mechanical engineering from the University of Victoria, Victoria, BC, Canada, in 2012, and is currently a Professor with Beihang University, Beijing, China. 
	
	He is a member of SAE International and ASME and serves as an Associate Editor for several leading journals, including IEEE \textsc{Transactions on Intelligent Vehicles}, IEEE \textsc{Transactions on Vehicular Technology}, and \textsl{Mechanical Systems and Signal Processing}. He was a recipient of the 2017 IEEE \textsc{Transactions on Fuzzy Systems} Outstanding Paper Award, the 2018 SAE Ralph R. Teetor Educational Award, the 2019 IEEE Vehicular Technology Society Best Vehicular Electronics Paper Award, the 2022 IEEE IES Early Career Award, the 2025 SAE Forest R. McFarland Award, and the 2026 IEEE Bimal Bose Award for Industrial Electronics Applications in Energy Systems.
\end{IEEEbiography}

\begin{IEEEbiography}[{\includegraphics[width=1in,height=1.25in,clip,keepaspectratio]{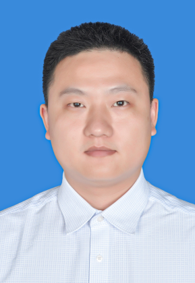}}]
	{Tianshi Xu} 
	received the master's degree from Jinan University, Guangzhou, China, in 2014. He is currently the Director of AI Innovation and Applications at GRG Banking Equipment Co., Ltd. He has served as the technical lead for the development of the Wonda series of large language models. His research interests include large language models, multimodal learning, and embodied intelligence.
\end{IEEEbiography}

\end{document}